\documentclass[letterpaper]{article} 
\usepackage{aaai2027}  
\usepackage[hyphens]{url}  
\usepackage{graphicx} 
\usepackage{natbib}  
\usepackage{caption} 
\usepackage{algorithm}
\usepackage{algorithmic}

\usepackage{amsmath}
\usepackage{amssymb}
\usepackage{mathtools}
\usepackage{amsthm}
\usepackage{multirow}
\usepackage{graphicx}
\usepackage[table]{xcolor}
\usepackage{booktabs}
\usepackage{float}
\usepackage{array}
\usepackage{booktabs}
\usepackage{pifont}

\usepackage{tabularx}
\usepackage{makecell}

\newcolumntype{C}[1]{>{\centering\arraybackslash}m{#1}}
\newcolumntype{Y}{>{\centering\arraybackslash}X}

\usepackage{newfloat}
\usepackage{listings}
\DeclareCaptionStyle{ruled}{labelfont=normalfont,labelsep=colon,strut=off} 
\floatstyle{ruled}
\newfloat{listing}{tb}{lst}{}
\floatname{listing}{Listing}

\usepackage{booktabs}

\title{Physical-Semantic Guided Underwater Image Enhancement via Label-Free Transmission Estimation}
\author{
    Ying Zhang\textsuperscript{\rm 1,2},
    Yuquan Wu\textsuperscript{\rm 1,2}\corresponding,
    Yali Li\textsuperscript{\rm 3}
}
\affiliations{
    \textsuperscript{\rm 1}National Key Laboratory of Space Integrated Information System, \\
    Institute of Software, Chinese Academy of Sciences, Beijing, China\\
    \textsuperscript{\rm 2}University of Chinese Academy of Sciences, Beijing, China\\
    \textsuperscript{\rm 3}Department of Electronic Engineering, Tsinghua University, Beijing, China\\
    \{zhangying2024, yuquan\}@iscas.ac.cn, liyali13@tsinghua.edu.cn
}

\begin{document}

\maketitle

\begin{abstract}
Underwater image enhancement remains challenging due to complex degradation patterns caused by light absorption and scattering. 
While transmission maps can capture the spatially varying degradation, they lack real labels and are insufficient for reliable global color recovery.
To address the above limitations, we propose a Physical-Semantic Guided Underwater Image Enhancement (PS-UIE) method. 
Specifically, for transmission estimation, we develop a label-free strategy that bridges the degradation profile derived from a vision-language model (VLM) and a physically grounded Jerlov attenuation space, reformulating free-parameter regression as physically constrained attenuation inference. 
By doing so, our strategy enables the construction of effective transmission priors without requiring transmission labels, thus reducing the dependence on imperfect supervision.
For image enhancement, PS-UIE employs a dual-prior guidance mechanism, where the physical prior characterizes spatial degradation intensity and the semantic prior provides image-level appearance guidance, enabling targeted correction of non-uniform degradation and improved color consistency.
Extensive experiments demonstrate that our method achieves state-of-the-art (SOTA) performance across multiple benchmarks.
\end{abstract}


\begin{figure}[!t]
\centering{\includegraphics[width=0.47\textwidth]{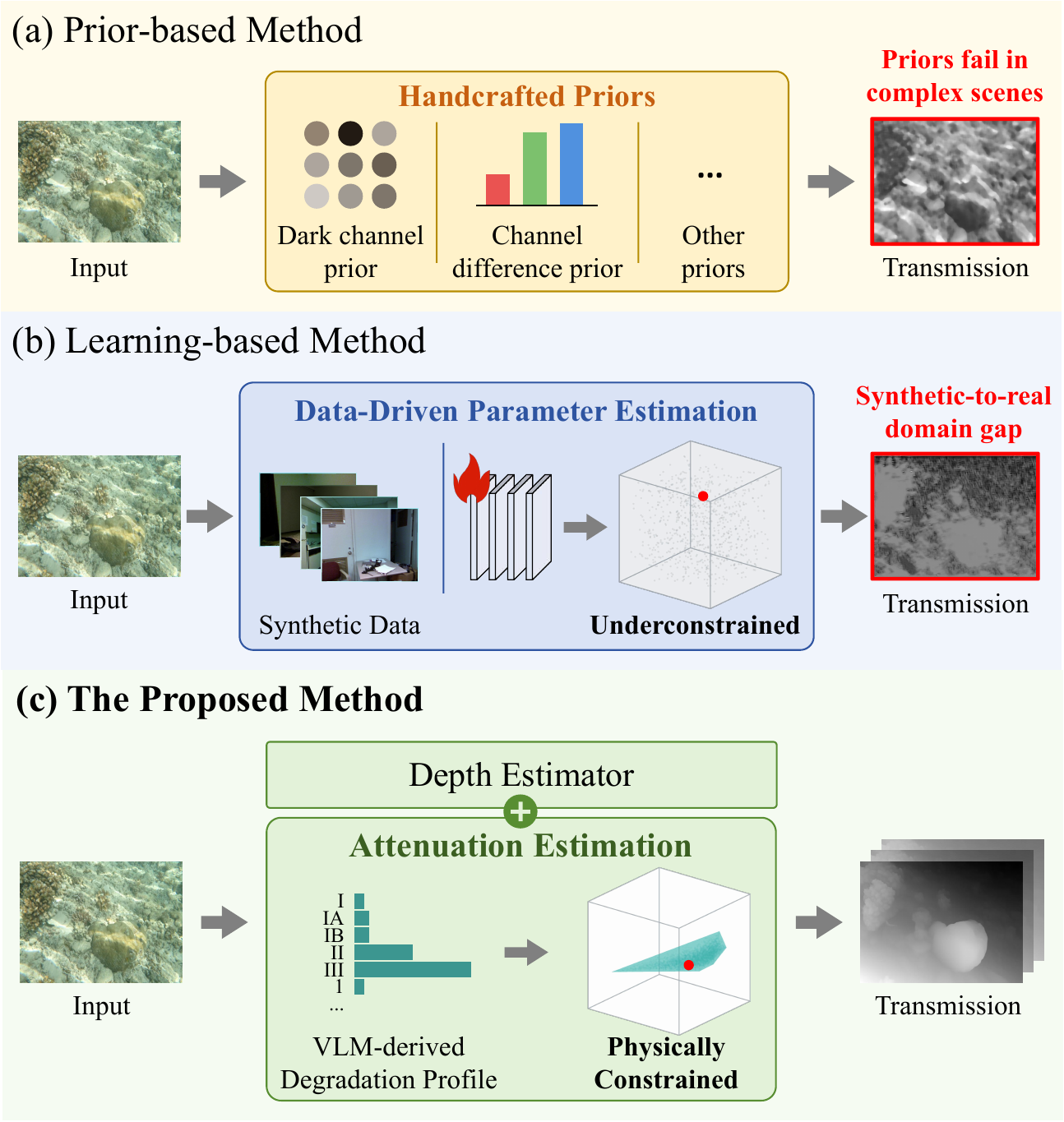}}
\caption{Comparison of transmission estimation without real transmission labels. 
(a) Prior-based methods rely on handcrafted assumptions and may fail in complex scenes. 
(b) Learning-based methods directly regress parameters in an unconstrained space under synthetic supervision, suffering from a synthetic-to-real domain gap. 
(c) Our LFTE constrains attenuation inference within the physically grounded Jerlov space and combines it with estimated depth to construct the transmission prior.
}
\label{fig:motivation}
\end{figure}

\section{Introduction}
\label{sec:intro}
Due to wavelength-dependent light absorption and scattering, underwater images often suffer from color distortion, contrast degradation, and detail loss, which impair the visibility of scene information \cite{UIEB}. Underwater image enhancement (UIE) aims to recover clear and visually natural content from degraded observations. Given the spatially non-uniform and spectrally selective nature of underwater degradation, effective UIE methods should perform locally adaptive correction based on degradation severity while restoring a globally reliable and consistent color appearance.

Compared with direct UIE methods \cite{U-Shape, SMDR-IS, SS-UIE, DCD-UIE}, transmission-based approaches \cite{USe-ReDI-Net, HybrUR, PUGAN, TAFormer, PA-Diff} explicitly characterize spatially varying degradation, providing physical guidance for locally adaptive correction. However, they still face two major limitations. 
First, real transmission labels are generally unavailable, making transmission estimation challenging. Traditional methods \cite{DCP, UDCP, GDCP} estimate transmission using handcrafted priors, as shown in Fig. \ref{fig:motivation}(a). Although label-free, idealized assumptions often break down under complex underwater conditions. Learning-based methods instead rely mainly on synthetic supervisory signals \cite{PUGAN}, but the synthetic-to-real domain gap limits their generalization to real-world degradation, as shown in Fig. \ref{fig:motivation}(b).
Second, transmission alone is insufficient to fully support high-quality UIE. Although transmission maps characterize the spatial distribution of degradation and support degradation-aware restoration, they provide no explicit image-level reference for the tone and color of restored images. Relying solely on transmission may fail to recover global color appearance and maintain visual consistency.

To address the above limitations, we propose \textbf{P}hysical-\textbf{S}emantic guided \textbf{U}nderwater \textbf{I}mage Enhancement (\textbf{PS-UIE}), a dual-prior-guided framework that integrates spatial degradation modeling with image-level appearance guidance.
Specifically, the physical prior characterizes spatially varying degradation for locally adaptive correction.
To construct the physical prior without real transmission labels, we develop a \textbf{L}abel-\textbf{F}ree \textbf{T}ransmission \textbf{E}stimation (\textbf{LFTE}) strategy.
Instead of directly regressing transmission maps or attenuation parameters from synthetic labels, LFTE reformulates highly underconstrained free-parameter estimation as physically constrained attenuation inference, thereby narrowing the solution space and reducing reliance on synthetic supervision (Fig. \ref{fig:motivation}(c)). To this end, we construct a physically feasible attenuation space based on the optical attenuation characteristics of Jerlov water types. Since variations in water attenuation are often reflected in distinct global degradation appearances \cite{UWCNN}, we propose to leverage the VLM-derived degradation profile \cite{CLIP} to provide appearance-aware conditioning for attenuation inference within the physically grounded Jerlov space. Combined with monocular depth estimates \cite{Depth_Anything, DepthPro}, LFTE constructs the transmission prior without requiring transmission labels.

Moreover, we introduce a semantic prior as image-level appearance guidance to promote natural and consistent tone and color restoration.
VLMs such as CLIP can capture image-level attributes related to quality, color, and illumination \cite{CLIPIQA,CLIPLIT}. These high-level representations provide global appearance references for image restoration. 
Motivated by this, we encode a generic underwater scene description to provide a stable global appearance reference without relying on potentially unstable content recognition under severe underwater degradation.
Together, the physical and semantic priors form the dual-prior guidance mechanism of PS-UIE, coordinating degradation-aware spatial calibration with semantic appearance regulation for effective underwater image enhancement.
Our contributions are summarized as follows:
\begin{itemize}
    \item We propose PS-UIE, a dual-prior-guided framework for underwater image enhancement. The physical prior captures spatially varying degradation, while the semantic prior provides an image-level appearance reference, enabling locally adaptive correction and natural, consistent appearance restoration.
    \item We propose LFTE, a transmission-prior construction strategy that uses the VLM-derived degradation profile to provide appearance-aware conditioning within the Jerlov attenuation space, replacing unconstrained regression with physically constrained inference without transmission supervision.
    \item Extensive experiments on multiple benchmark datasets demonstrate that our method outperforms existing state-of-the-art approaches.
\end{itemize}

\renewcommand{\dblfloatpagefraction}{.9}
\begin{figure*}
\centering{\includegraphics[width=\textwidth]{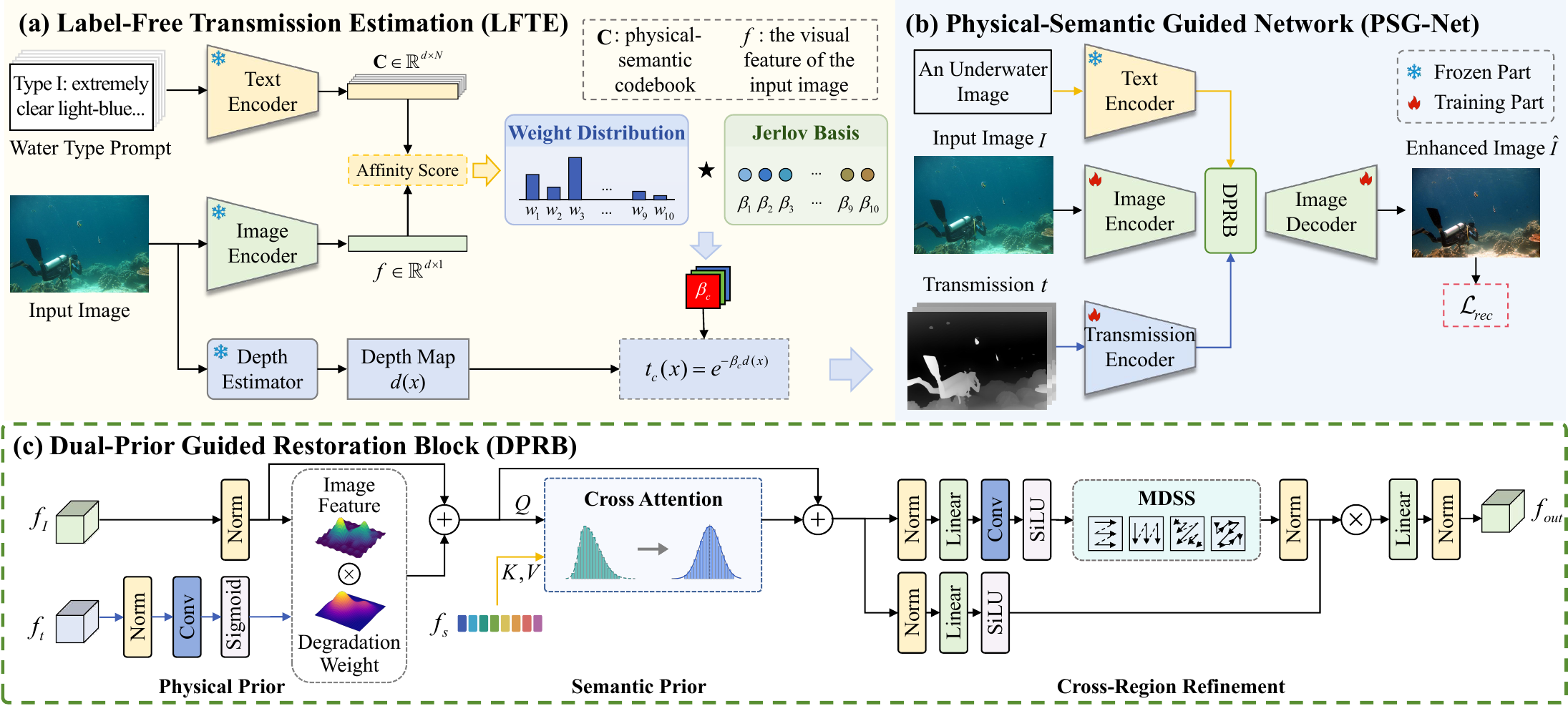}}
\caption{Overall architecture of PS-UIE. 
(a) LFTE constructs an attenuation prior within the physically grounded Jerlov space under the guidance of the VLM-derived degradation profile and combines it with estimated depth to obtain the transmission prior.
(b) PSG-Net adopts a three-branch encoder and a progressive decoder for physical-semantic guided enhancement.
(c) DPRB first uses the physical prior to correct spatially non-uniform degradation and the semantic prior to calibrate global color and appearance, followed by cross-region refinement to model cross-region dependencies for structure and detail restoration.}
\label{fig:network}
\end{figure*}

\section{Related Work}
\subsection{Underwater Image Enhancement}
Existing UIE methods can be broadly categorized into physics-based and deep learning-based approaches. 
Traditional physics-based methods \cite{DCP, UDCP, GDCP} typically employ handcrafted priors derived from underwater imaging processes to recover clear images. However, due to their idealized assumptions, these prior-based methods often exhibit limited correction capability in complex underwater scenes.
Data-driven deep learning-based methods instead employ CNNs \cite{UIEB, SMDR-IS}, Transformers \cite{U-Shape, GS-Transformer}, diffusion models \cite{DM_underwater, WF-Diff, CLIP-UIE}, and state-space models (SSMs) \cite{S4, PixMamba, SS-UIE} to directly learn the mapping from degraded to clear images, substantially improving enhancement performance. Nevertheless, such methods often struggle to model spatially non-uniform optical attenuation.
To improve the perception of spatially varying degradation, several methods \cite{UColor, MTUR-Net, PUGAN, TAFormer, CTGAN} further introduce transmission as a physical prior. PUGAN \cite{PUGAN} trains a transmission estimator on synthetic data and uses the predicted transmission to quantify scene degradation. CTGAN \cite{CTGAN} estimates medium transmission using a prior-based method and employs it to guide feature-similarity modeling for spatially non-uniform turbidity. 
Due to the lack of real-world transmission labels, these approaches rely on synthetic data or empirical priors. This dependence limits their real-world performance, driving us to explore a label-free transmission estimation strategy.

\subsection{Vision-Language Model for Image Restoration}
VLMs \cite{Blip2, VisionZip, siglip2}, such as CLIP \cite{CLIP}, have been increasingly employed to guide image restoration owing to their transferable cross-modal representations.
UIE-CLIP \cite{UIE-CLIP} leverages CLIP as a perceptual constraint aligned with human perception.
CLIP-UIE \cite{CLIP-UIE} uses a CLIP classifier to incorporate in-air domain priors for visually natural enhancement.
However, these methods primarily leverage CLIP to constrain the final visual appearance, while overlooking the underlying underwater degradation mechanisms that cause image quality deterioration.
Several works have extended CLIP beyond high-level semantics to enable degradation perception.
DA-CLIP \cite{DACLIP} designs degradation-aware textual prompts to perceive degradation types and provide priors for all-in-one image restoration.
LDP \cite{LDP} leverages CLIP to capture disparity information from dual-pixel data for defocus deblurring.
The role of CLIP in physically grounded underwater degradation modeling remains underexplored, and this work provides an attempt to connect CLIP with transmission modeling for UIE.

\section{Method}
Fig.~\ref{fig:network} illustrates the overall framework of our PS-UIE, which follows a two-stage design. Given an input image $I$, PS-UIE first constructs the physical prior transmission $t$ through LFTE, and then employs the Physical-Semantic Guided Network (PSG-Net) to generate the enhanced image $\hat{I}$ under the joint guidance of physical degradation information and global semantic information. 
Specifically, LFTE uses CLIP-derived degradation profile to condition attenuation inference within the physically grounded Jerlov space, instead of directly regressing free attenuation parameters.
Thus, CLIP provides only degradation cues, while the Jerlov space constrains attenuation estimation, thereby narrowing the solution space and reducing sensitivity to CLIP representation bias.
LFTE then combines the inferred attenuation with monocular depth estimates to generate the transmission.

PSG-Net adopts a three-branch encoder and single-branch decoder architecture. 
The image and transmission branches employ multi-scale ResBlocks to extract the image feature $f_I$ and transmission feature $f_t$, respectively, with $f_I,f_t\in\mathbb{R}^{H\times W\times C}$. The semantic branch uses a pretrained CLIP text encoder to encode a generic underwater scene prompt into the semantic feature $f_s\in\mathbb{R}^{L\times C_s}$. Here, $H,W$ are spatial dimensions, $L$ is the text token count, and $C,C_s$ are feature dimensions.
The decoder is composed of stacked Dual-Prior Guided Restoration Blocks (DPRBs), which use $f_t$ and $f_s$ as physical and semantic guidance, respectively, to calibrate $f_I$ and progressively reconstruct the enhanced image.
PSG-Net is optimized using a pixel-wise $L_1$ reconstruction loss:
\begin{equation}
    \mathcal{L}_{rec} = ||\hat{I}-I_{ref}||_1,
\end{equation}
where $I_{ref}$ denotes the reference image.

\subsection{Label-free Transmission Estimation}
\label{sec:LFTE}
Following the Beer–Lambert attenuation form, the channel-wise transmission prior is constructed as
\begin{equation} 
\label{eq:transmission}
    t_c(x) = e^{-\beta_cd(x)},
\end{equation}
where $d$ denotes the scene depth, and $\beta$ is the attenuation coefficient. We further denote the attenuation coefficient across RGB channels as $\boldsymbol{\beta}=[\beta_R,\beta_G,\beta_B]^T$.
For scene depth, we employ the pretrained monocular depth estimator \cite{Depth_Anything_v2, Depth_Anything_v3, DepthPro} to predict the depth $d(x)$. 
In contrast, due to the absence of real physical labels, directly regressing the attenuation coefficients $\boldsymbol{\beta}$ remains a highly underconstrained problem.

Jerlov classifies water bodies into ten representative types spanning clear oceanic to turbid coastal waters and provides their measured attenuation coefficients, based on which we construct a physically meaningful Jerlov attenuation basis $\mathbf{B} = [\boldsymbol{\beta}_1, \boldsymbol{\beta}_2, \dots, \boldsymbol{\beta}_N] \in \mathbb{R}^{3 \times N}$.
Here, $N=10$ denotes the total number of water types, and $\boldsymbol{\beta}_n$ represents the specific attenuation coefficient vector for the $n$-th type, whose empirical values are adopted from \cite{UWCNN}.
Previous studies have shown that physically feasible attenuation coefficients form a bounded manifold in the RGB space and broadly fall within the Jerlov range \cite{Akkaynak2017}, supporting the practical applicability of the Jerlov constraint across diverse underwater conditions.
Motivated by this, we extend the discrete Jerlov attenuation basis to a continuous parameter space by modeling the attenuation coefficient $\boldsymbol{\beta}$ as a convex combination of the $N$ basis vectors:
\begin{equation}
    \boldsymbol{\beta} = \sum\nolimits_{n=1}^{N} w_n \boldsymbol{\beta}_n,
    \quad \text{s.t. } \sum w_n = 1,\ w_n \ge 0.
\end{equation}

Different water types are typically associated with distinct global degradation appearances, including variations in transparency, scattering, and color tendency. 
Given that VLMs such as CLIP are capable of capturing holistic appearance variations, the proposed method leverages them to extract appearance-level degradation cues, which are subsequently used to predict the weights $w_n$.
Specially, we construct a set of prompts $\mathcal{P}$ based on the typical degradation characteristics of different water types:
\begin{equation}
    \mathcal{P} = \{p_n\}_{n=1}^N,
\end{equation}
where $p_n$ denotes the prompt for the $n$-th water type. Frozen CLIP image and text encoders then map $I(x)$ and the Jerlov prompts into a shared latent space:
\begin{equation}
    \begin{aligned}
        f=\Phi_{img}^{CLIP}(I(x)), \mathbf{C}=\Phi_{text}^{CLIP}(\mathcal{P}),
    \end{aligned}
\end{equation}
where $f\in\mathbb{R}^{d\times1}$ is the visual feature, and $\mathbf{C}=[\boldsymbol{c}_1, \boldsymbol{c}_2, ..., \boldsymbol{c}_N]\in\mathbb{R}^{d\times N}$ denotes the physical-semantic codebook.
The response vector of the input image in the Jerlov basis is thus given by:
\begin{equation}
    \mathbf{r} = f^T\mathbf{C} = [ \langle f, \boldsymbol{c}_1 \rangle, \dots, \langle f, \boldsymbol{c}_N \rangle ].
\end{equation}
A temperature-scaled Softmax is then applied to $\mathbf{r}$ to obtain the weight distribution $\mathbf{w}\in\Delta^{N-1}$:
\begin{equation}
    \mathbf{w} = \sigma_\tau(\mathbf{r}) = \frac{\exp(\mathbf{r}/\tau)}{\|\exp(\mathbf{r}/\tau)\|_1},
\end{equation}
where $\tau$ is the temperature coefficient, empirically set to 0.001.
The attenuation coefficient is accordingly estimated as the weighted combination over the Jerlov basis:
\begin{equation}
    \boldsymbol{\beta} = \mathbb{E}_{\mathbf{w}}[\mathbf{B}]
    = \sum\nolimits_{n=1}^{N} w_n \boldsymbol{\beta}_n
    = \mathbf{B}\mathbf{w}.
\end{equation}
Finally, substituting the estimated $\boldsymbol{\beta}$ and the depth map $d(x)$ into Eq.~\eqref{eq:transmission} yields the transmission map.
This strategy constructs spatial degradation guidance under the constraint of the Jerlov attenuation space, without requiring attenuation-coefficient or transmission labels.

\begin{table*}
    \centering
    \setlength{\tabcolsep}{3pt}
    \begin{tabularx}{\textwidth}{C{1.1cm}|C{1.4cm}|C{1.4cm}C{1.3cm}C{1.4cm}C{1.2cm}C{1.5cm}C{1.9cm}C{1.6cm}C{1.6cm}|C{1.0cm}}
    \toprule
        Dataset & Metric & U-Shape & PUGAN & WF-Diff & CECF & PixMamba & Mamba-UIE & UIE-CLIP & CLIP-UIE & Ours \\ 
        \midrule
        \multirow{4}{*}{LSUI} & PSNR $\uparrow$ & 23.49 & 23.21 & 23.74 & 23.70 & 25.60 & 25.15 & 24.50 & \underline{26.91} & \textbf{27.76} \\
        ~ & SSIM $\uparrow$ & 0.763 & 0.764 & 0.845 & 0.748 & 0.824 & \underline{0.872} & 0.853 & 0.833 & \textbf{0.886} \\
        ~ & LPIPS $\downarrow$ & 0.318 & 0.382 & 0.202 & 0.282 & 0.278 & 0.165 & \underline{0.155} & 0.202 & \textbf{0.137} \\
        ~ & FID $\downarrow$ & 43.75 & 54.00 & 33.16 & 34.44 & 34.91 & \underline{26.09} & 28.46 & 27.71 & \textbf{22.97} \\
        \midrule
        \multirow{4}{*}{UIEB} & PSNR $\uparrow$ & 20.23 & 20.90 & 19.03 & 20.29 & 22.03 & 22.54 & 23.11 & \textbf{24.01} & \underline{23.87} \\ 
        ~ & SSIM $\uparrow$ & 0.754 & 0.792 & 0.845 & 0.721 & 0.841 & \underline{0.910} & 0.908 & 0.860 & \textbf{0.917} \\ 
        ~ & LPIPS $\downarrow$ & 0.378 & 0.418 & 0.233 & 0.319 & 0.299 & \underline{0.141} & 0.145 & 0.313 & \textbf{0.125}\\ 
        ~ & FID $\downarrow$ & 66.91 & 74.01 & 50.71 & 44.38 & 44.36 & 36.87 & \underline{36.59} & 41.92 & \textbf{35.52}\\
        \midrule
        \multirow{2}{*}{C60} & UIQM $\uparrow$ & 2.064 & 2.381 & 2.625 & 2.430 & 2.514 & 2.320 & \underline{2.635} & 2.294 & \textbf{2.928} \\
        ~ & UCIQE $\uparrow$ & 0.441 & \textbf{0.476} & 0.437 & \underline{0.470} & 0.465 & 0.444 & 0.454 & 0.466 & 0.465 \\
        \midrule
        \multirow{2}{*}{SQUID} & UIQM $\uparrow$ & 1.862 & 2.064 & 2.346 & 1.919 & 2.705 & 2.322 & \underline{2.948} & 2.168 & \textbf{3.110} \\
        ~ & UCIQE $\uparrow$ & 0.426 & 0.444 & 0.391 & 0.444 & \underline{0.452} & 0.423 & 0.438 & \textbf{0.457} & 0.441 \\
    \bottomrule
    \end{tabularx}
    \caption{Quantitative evaluation results on LSUI \cite{U-Shape}, UIEB \cite{UIEB}, C60 \cite{UIEB}, and SQUID \cite{SQUID} datasets. \textbf{Bold} and \underline{underline} indicate the best and second-best results, respectively.}
    \label{tab:results}
\end{table*}

\renewcommand{\dblfloatpagefraction}{.9}
\begin{figure*}
\centering{\includegraphics[width=\textwidth]{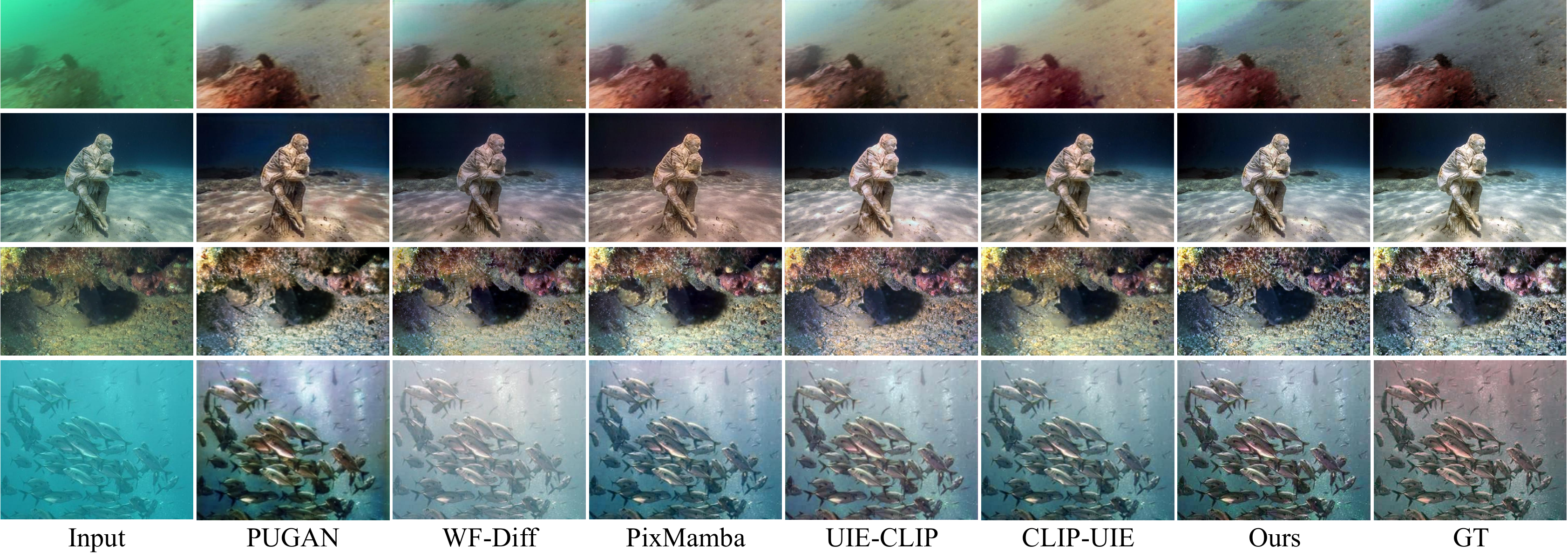}}
\caption{Visual comparison on LSUI (top two) \cite{U-Shape} and UIEB (bottom two) \cite{UIEB} datasets.}
\label{fig:LSUI_UIEB}
\end{figure*}

\renewcommand{\dblfloatpagefraction}{.9}
\begin{figure*}
\centering{\includegraphics[width=\textwidth]{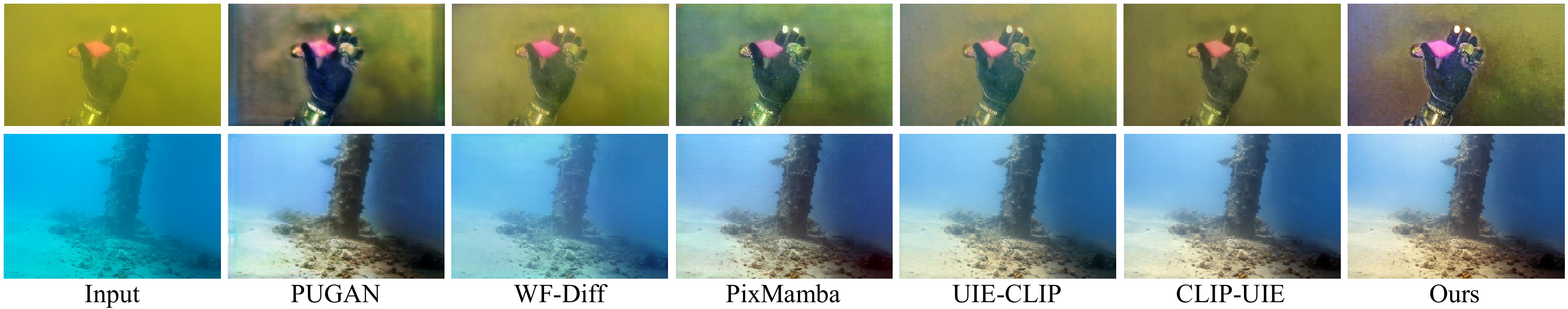}}
\caption{Visual comparison results on C60 (top) \cite{UIEB} and SQUID (bottom) \cite{SQUID} datasets.}
\label{fig:C60_SQUID}
\end{figure*}

\begin{figure*}[t]
\centering{\includegraphics[width=\textwidth]{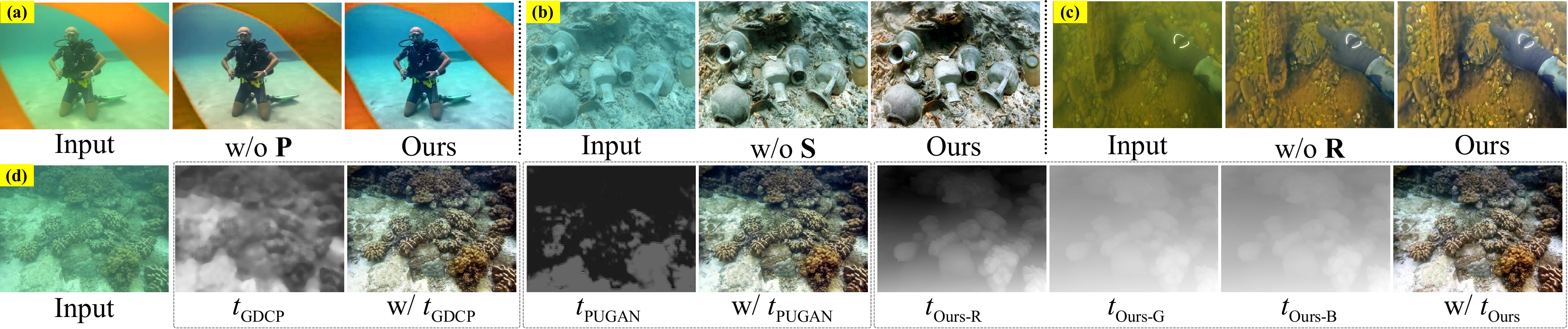}}
\caption{Visual results of ablation studies on (a) the physical prior, (b) the semantic prior, (c) CRR, and (d) physical priors (transmission) estimated by GDCP \cite{GDCP}, PUGAN \cite{PUGAN}, and our LFTE.}
\label{fig:Alation}
\end{figure*}

\subsection{Dual-Prior Guided Restoration Block}
\label{sec:MPRB}
As shown in Fig. \ref{fig:network}(c), given the image feature $f_I$, transmission feature $f_t$, and semantic feature $f_s$, DPRB first uses the transmission feature to characterize local degradation distributions and the semantic feature to provide global appearance guidance, then employs multi-directional selective scanning to further refine cross-region structures and details.

\textbf{Physical Prior.}
The physical prior calibrates the image feature according to the spatial distribution of local degradation. Specifically, the transmission feature $f_t$ is first used to generate degradation-aware modulation weights:
\begin{equation}
W_d=\operatorname{Sigmoid}\big(\operatorname{Conv}(\operatorname{Norm}(f_t))\big).
\end{equation}
The resulting weights are then applied to spatially modulate the image feature:
\begin{equation}
f'_I=\operatorname{Norm}(f_I)\odot W_d+\operatorname{Norm}(f_I).
\end{equation}
By enhancing the representation of local degradation variations, the physical prior enables the network to focus more strongly on severely degraded regions while avoiding over-correction in mildly degraded areas.

\textbf{Semantic Prior.}
The semantic prior provides a global appearance reference to further calibrate the image feature. Specifically, the physically calibrated feature $f'_I$ is projected into the query $\mathbf{Q}$, while the semantic feature $f_s$ is projected into the key $\mathbf{K}$ and value $\mathbf{V}$. Cross-attention is subsequently employed to obtain the semantically calibrated feature $f''_I$:
\begin{equation}
f''_I=\operatorname{Softmax}\left(\frac{\mathbf{Q}\mathbf{K}^{T}}{\sqrt{d_k}}\right)\mathbf{V},
\end{equation}
where $\sqrt{d_k}$ serves as a normalization factor. By incorporating global appearance information, the semantic prior helps alleviate color distortion and promotes more natural and consistent color restoration across the image.

\textbf{Cross-Region Refinement (CRR).}
Degradation of structures and details in underwater images often exhibit cross-region correlations, making it necessary to model long-range dependencies across spatial regions for effective detail restoration. To this end, we introduce an SSM \cite{S4} with linear computational complexity to enable efficient interactions between distant regions.
However, conventional orthogonal scans propagate information mainly along the horizontal and vertical directions, limiting their ability to capture irregular cross-region dependencies. Therefore, we propose Multi-Directional Selective Scan (MDSS), which scans features along horizontal, vertical, diagonal, and zig-zag directions to capture intricate spatial dependencies. Given an input feature $f''_I$, MDSS-based spatial modeling is applied to extract long-range contextual representations:
\begin{equation}
\begin{aligned}
h &= \operatorname{SiLU}\left(
\operatorname{Conv}\left(
\operatorname{Linear}\left(
\operatorname{Norm}(f''_I)
\right)\right)\right),\\
z &= \operatorname{Norm}\left(\operatorname{MDSS}(h)\right).
\end{aligned}
\end{equation}
In parallel, a gating branch generates the modulation signal $g = \text{SiLU}(\text{Linear}(\text{Norm}(f''_I)))$.
The two branches are then fused via element-wise interaction:
\begin{equation}
    f_{out}=\text{Norm}(\text{Linear}(z\odot g)).
\end{equation}
Through long-range modeling, CRR refines the calibrated features by aggregating complementary information across regions, thereby improving structural and detail restoration.

\section{Experiment}
\subsection{Experimental Settings}
{\noindent\textit{Implementation Details.}}
Our model is implemented in PyTorch and optimized using Muon \cite{muon} with an initial learning rate of $2\times10^{-4}$ and MultiStepLR decay. The batch size is set to 8, and the input images are resized to $256\times256$ during training.

{\noindent\textit{Datasets.}}
We evaluate PS-UIE on UIEB \cite{UIEB}, LSUI \cite{U-Shape}, and SQUID \cite{SQUID}. UIEB provides 800 paired images for training, 90 for testing, and 60 challenging no-reference images (C60). LSUI contains 3,879 training pairs and 400 test pairs. SQUID includes 57 real-world no-reference underwater images for generalization evaluation.

{\noindent\textit{Evaluation Metrics.}}
For paired datasets, we use PSNR \cite{psnr}, SSIM \cite{ssim}, LPIPS \cite{lpips}, and FID \cite{fid}. For no-reference datasets, we use UIQM \cite{uiqm} and UCIQE \cite{uciqe}.

\subsection{Enhancement Results and Comparison}
We compare our PS-UIE with recent UIE methods, including U-Shape \cite{U-Shape}, PUGAN \cite{PUGAN}, WF-Diff \cite{WF-Diff}, CECF \cite{CECF}, PixMamba \cite{PixMamba}, Mamba-UIE \cite{Mamba-UIE}, UIE-CLIP \cite{UIE-CLIP}, and CLIP-UIE \cite{CLIP-UIE}.
For fair comparison, all methods are implemented using their official source codes and trained on the same training dataset following the experimental settings recommended by their authors.

{\noindent\bf{Evaluation on Full-Reference Datasets.}}
We compare our PS-UIE with recent approaches on the LSUI and UIEB test sets (Table \ref{tab:results}). 
Quantitative results show that our method achieves SOTA performance across most metrics, demonstrating strong reconstruction accuracy and perceptual consistency.
On the LSUI dataset, PS-UIE achieves an LPIPS of 0.137, improving 11.6\% over the second-best UIE-CLIP (0.155); on the UIEB dataset, it achieves 0.125, an 11.3\% improvement over the second-best Mamba-UIE (0.141).
Visual comparisons in Fig. \ref{fig:LSUI_UIEB} further validate the effectiveness of our proposed method.
Benefiting from the joint guidance of physical and semantic priors, our method achieves more accurate color restoration and enhanced details on LSUI.
On UIEB with severe bluish color casts, our approach remains robust and can even mitigate artifacts present in the ground-truth images, restoring image contrast while alleviating the reddish tone caused by background over-enhancement.

{\noindent\bf{Evaluation on No-Reference Datasets.}}
We further evaluate our method on the no-reference C60 and SQUID datasets, with quantitative results reported in Table \ref{tab:results}.
Our method achieves the highest UIQM score and remains competitive in UCIQE.
Specifically, on the UIQM metric, our method achieves 2.928 on the C60 dataset, improving 11.1\% over the second-best UIE-CLIP (2.635); on the SQUID dataset, it reaches 3.110, a 5.5\% improvement over UIE-CLIP (2.948).
Although PUGAN and CLIP-UIE achieve higher UCIQE scores, as shown in Fig. \ref{fig:C60_SQUID}, our method more effectively removes over-enhancement artifacts compared to PUGAN, while producing finer details and more natural colors than CLIP-UIE.
These results demonstrate a more favorable trade-off between color correction and detail preservation.

\begin{table}[t]
    \centering
    \begin{tabular}{C{0.2cm}l|C{0.78cm}C{0.78cm}C{0.78cm}C{0.78cm}}
        \toprule
        ~ & Variant & PSNR$\uparrow$ & SSIM$\uparrow$ & LPIPS$\downarrow$ & FID$\downarrow$ \\
        \midrule
        \multirow{4}{*}{\textbf{P}}
        & (a) w/o P       & 23.28 & 0.911 & 0.136 & 36.92 \\
        & (b) w/o $\beta$ & 23.38 & 0.910 & 0.129 & 35.21 \\
        & (c) w/ $t_{GDCP}$     & 23.32 & 0.913 & 0.132 & 38.31 \\
        & (d) w/ $t_{PUGAN}$    & 23.42 & 0.917 & 0.125 & 37.86 \\
        \midrule
        \multirow{5}{*}{\textbf{S}}
        & (e) w/o S       & 23.04 & 0.916 & 0.133 & 38.79 \\
        & (f) w/ RAM      & 23.16 & 0.909 & 0.142 & \textbf{35.04} \\
        & (g) w/ BLIP-2   & 23.44 & 0.913 & 0.135 & 38.00 \\
        & (h) w/ Qwen2-VL & 22.45 & 0.906 & 0.146 & 40.22 \\
        \midrule
        \multirow{2}{*}{\textbf{R}}
        & (i) w/o R     & 23.40 & 0.911 & 0.133 & 35.96 \\
        & (j) w/ SS2D     & 23.32 & 0.910 & 0.135 & 37.58 \\
        \midrule
        \multicolumn{2}{c|}{\textbf{Full Model}}
        & \textbf{23.87} & \textbf{0.917} & \textbf{0.125} & 35.52 \\
        \bottomrule
    \end{tabular}
    \caption{Ablation studies of the physical prior (\textbf{P}), semantic prior (\textbf{S}), and CRR (\textbf{R}) in PS-UIE on UIEB \cite{UIEB}.}
    \label{tab:ablation}
\end{table}

\subsection{Ablation Study}
To validate the contribution of each component in PS-UIE, we conduct systematic ablation studies on UIEB \cite{UIEB}, focusing on the physical prior, semantic prior, and CRR. The results are reported in Table~\ref{tab:ablation} and Fig. \ref{fig:Alation}. 

{\noindent\bf{Effectiveness of Physical Prior.}}
To assess the physical prior, we first remove it from the full model. As shown in Table~\ref{tab:ablation}(a), w/o P reduces PSNR by 0.59 dB. The visual results in Fig.~\ref{fig:Alation}(a) also show weaker region-adaptive correction without spatial degradation guidance. We then fix the channel attenuation coefficient $\boldsymbol{\beta}$ to $[1,1,1]$ (w/o $\beta$) to evaluate the effect of CLIP-guided attenuation estimation. As reported in Table~\ref{tab:ablation}(b), w/o $\beta$ improves PSNR by only 0.10 dB over w/o P. Although depth preserves the spatial degradation structure, identical attenuation across channels cannot capture wavelength-dependent degradation. To compare LFTE with representative transmission estimation methods, we replace its transmission prior with those estimated by GDCP \cite{GDCP} and PUGAN \cite{PUGAN}, respectively. In Table~\ref{tab:ablation}(c) and (d), w/ $t_{GDCP}$ and w/ $t_{PUGAN}$ improve PSNR by only 0.04 dB and 0.14 dB over w/o P, respectively, compared with the 0.59 dB gain of our LFTE. 
As shown in Fig.~\ref{fig:Alation}(d), LFTE provides a more effective degradation prior for local correction.

{\noindent\bf{Effectiveness of Semantic Prior.}}
To assess the contribution of the semantic prior, we remove it from the full model. As shown in Table~\ref{tab:ablation}(e), w/o S decreases PSNR by 0.83 dB, confirming that image-level semantic guidance helps correct global color distortions that local physical information alone cannot fully address, as shown in Fig.~\ref{fig:Alation}(b). 
To evaluate whether the richer semantic information provided by recent VLMs can offer more effective enhancement guidance than the generic prior, we further compare the generic prior with content-aware priors generated by RAM \cite{RAM}, BLIP-2 \cite{Blip2}, and Qwen2-VL \cite{Qwen2_VL}. Table~\ref{tab:ablation}(f)--(h) show that the generic prior achieves better overall performance. It avoids unstable content recognition under severe underwater degradation and provides more consistent image-level appearance guidance.

\begin{table}
    \centering
    \begin{tabular}{c|c c c }
    \toprule
		Method &  GDCP & PUGAN & Our LFTE \\
        \midrule
        MAE $\downarrow$ & 0.325 & 0.271 & 0.266 \\
        \bottomrule
    \end{tabular}
\caption{Quantitative evaluation results of transmission estimation methods.}
\label{tab:t_compare}
\end{table}

\begin{table}
    \centering
    \begin{tabular}{c|c c }
    \toprule
		Prompt Setting &  Pearson Correlation ($\mu \pm \sigma$) \\
        \midrule
        Baseline &  -0.15 $\pm$ 0.61 \\
        Ours &  0.76 $\pm$ 0.12 \\
        \bottomrule
    \end{tabular}
\caption{Pearson correlation between the estimated and reference attenuation coefficients under different prompt settings.}
\label{tab:beta_correlation}
\end{table}

{\noindent\bf{Effectiveness of CRR.}}
To assess the effectiveness of CRR, we remove it from the full model. As shown in Table~\ref{tab:ablation}(i), removing CRR (w/o R) decreases PSNR by 0.47 dB, confirming its contribution to structural and detail restoration, as also illustrated in Fig.~\ref{fig:Alation}(c). To assess MDSS in modeling complex degradation dependencies, we replace it with the standard SS2D module \cite{VMamba}. Table~\ref{tab:ablation}(j) shows that our MDSS improves PSNR by 0.55 dB over SS2D.

\subsection{Discussion and Analysis}
{\noindent\bf{Performance of the LFTE.}}
We further evaluate LFTE against other transmission estimation methods on 1,449 synthetic images \cite{UWCNN}, uniformly covering 10 Jerlov water types, using mean absolute error (MAE). Table \ref{tab:t_compare} shows that our method achieves the lower MAE.

{\noindent\bf{Consistency of CLIP-Derived Water-Type Affinities.}}
To assess whether the designed prompts enable CLIP to produce stable and discriminative water-type responses, we randomly select 200 scenes from the synthetic dataset \cite{UWCNN}, each rendered under 10 Jerlov water types. We compare type-name-only baseline prompts, which provide almost no explicit degradation information, with our degradation-aware prompts. For each prompt set, LFTE derives water-type affinities to infer attenuation coefficients within the Jerlov space. We then compute Pearson correlations between the estimated and reference coefficients. As shown in Table \ref{tab:beta_correlation}, our prompts yield higher and more stable correlations, indicating more reliable water-type responses for Jerlov basis weighting.

\begin{table}
    \centering
    \setlength{\tabcolsep}{4pt}
    \begin{tabular}{c|cccc}
        \toprule
        \multicolumn{5}{c}{\textbf{(a) Different Depth Estimators}} \\
        \midrule
        Estimator & DA-v1 & DA-v2 & DA-v3 & Depth Pro \\
        PSNR (dB) & 23.47 & 23.87 & 23.66 & 23.46 \\
        \bottomrule
    \end{tabular}

    \vspace{3pt}

    \begin{tabular}{c|ccc}
        \toprule
        \multicolumn{4}{c}{\textbf{(b) Depth Perturbations}} \\
        \midrule
        Perturbation & Edge Shift & Smoothing & Local Collapse \\
        $\Delta$PSNR (dB) & -0.173 & -0.138 & -0.126 \\
        \bottomrule
    \end{tabular}
    \caption{Robustness to different depth estimators and depth perturbations on UIEB \cite{UIEB}. DA denotes Depth Anything. $\Delta$PSNR is measured against the unperturbed result of 23.874 dB.}
    \label{tab:depth_robustness}
\end{table}

{\noindent\bf{Robustness to Depth Estimation.}}
We evaluate the robustness of the proposed PS-UIE to depth estimation using Depth Anything v1/v2/v3 \cite{Depth_Anything, Depth_Anything_v2, Depth_Anything_v3} and Depth Pro \cite{DepthPro}, as well as controlled perturbations to Depth Anything v2 predictions, including edge shifts, spatial smoothing, and local collapse. Table~\ref{tab:depth_robustness} shows stable performance across estimators and only minor PSNR drops under perturbations. Overall, although underwater degradation may affect depth estimation accuracy, PS-UIE uses the depth-derived transmission map only as soft spatial degradation guidance rather than for deterministic physical inversion, making it reasonably robust to depth estimation errors.

\begin{table}[t]
    \centering
    \setlength{\tabcolsep}{2.6pt}
    \begin{tabular}{c|cccc}
        \toprule
        Metric & Mamba-UIE & WF-Diff & CLIP-UIE & Ours \\
        \midrule
        FLOPs (G) & \underline{531.46} & 1202.98 & 360606.18 & \textbf{340.42} \\
        Runtime (s) & \textbf{0.101} & 0.263 & 50.862 & \underline{0.178} \\
        \bottomrule
    \end{tabular}
    \caption{Comparison of computational complexity and runtime at a resolution of $256\times256$ on UIEB \cite{UIEB}.}
    \label{tab:time}
\end{table}

{\noindent\bf{Computational Complexity.}}
Table~\ref{tab:time} reports the the computational complexity and average runtime of different methods. During inference, our method uses cached text features, as they remain unchanged across input images. Under this setting, our method requires $340.42$ GFLOPs and achieves an average runtime of $0.178$ s. Although PS-UIE incorporates CLIP and a pretrained depth estimator, its overall computational overhead remains manageable, achieving a favorable balance among enhancement performance and computational complexity.

\section{Conclusion}
In this work, we propose PS-UIE, a physical-semantic dual-prior-guided framework for underwater image enhancement. The physical prior characterizes spatially varying degradation for region-adaptive correction, while the semantic prior provides image-level appearance guidance for globally consistent restoration.
To construct the physical prior without transmission supervision, we develop LFTE, which uses the vision-language degradation profile to enable physically constrained attenuation inference within the Jerlov space and combines the inferred attenuation with monocular depth estimates.
Extensive experiments demonstrate that the proposed approach achieves superior performance on both full-reference and no-reference underwater image datasets.

\section*{Acknowledgments}
This work is supported by the Key Deployment Project of the Chinese Academy of Sciences (Grant No. KGFZD-145-26-25-2). This work is also supported by the National Natural Science Foundation of China under Grant No. 62631015.

\bibliography{ref}


\end{document}